\pdfoutput=1
\documentclass[10pt,twocolumn,letterpaper]{article}

\usepackage[pagenumbers]{cvpr}
\usepackage{cuted}
\usepackage{colortbl}

\definecolor{linkblue}{rgb}{0.21,0.49,0.74}
\definecolor{resultred}{RGB}{190,35,45}
\definecolor{resultblue}{RGB}{35,90,175}
\definecolor{oursbackground}{RGB}{237,244,251}
\definecolor{groupbackground}{RGB}{245,245,245}

\newcommand{\dbbest}[1]{\textcolor{resultred}{\textbf{#1}}}
\newcommand{\dbsecond}[1]{\textcolor{resultblue}{\underline{#1}}}
\newcommand{\blfootnote}[1]{%
  \begingroup
  \renewcommand{\thefootnote}{}%
  \begin{NoHyper}\footnotetext{#1}\end{NoHyper}%
  \addtocounter{footnote}{-1}%
  \endgroup
}

\usepackage[pagebackref,breaklinks,colorlinks,allcolors=linkblue]{hyperref}

\title{DBVC-HSI: Degradation Basis Vector Space for Multi-Degradation Hyperspectral Image Restoration}

\author{
Puhong Duan$^{1,2}$ \quad
Jiayu Wang$^{1,2,*}$ \quad
Wang Liu$^{1,2}$ \quad
Xudong Kang$^{1,2}$\\[4pt]
$^1$School of Artificial Intelligence and Robotics, Hunan University, Changsha, China\\
$^2$Yuelushan Center for Industrial Innovation, Changsha, China\\
{\tt\small \{puhong\_duan, jiayuwang, liuwa\}@hnu.edu.cn, xudong\_kang@163.com}
}

\begin{document}
\maketitle
\begin{strip}
\centering
\includegraphics[width=1\linewidth]{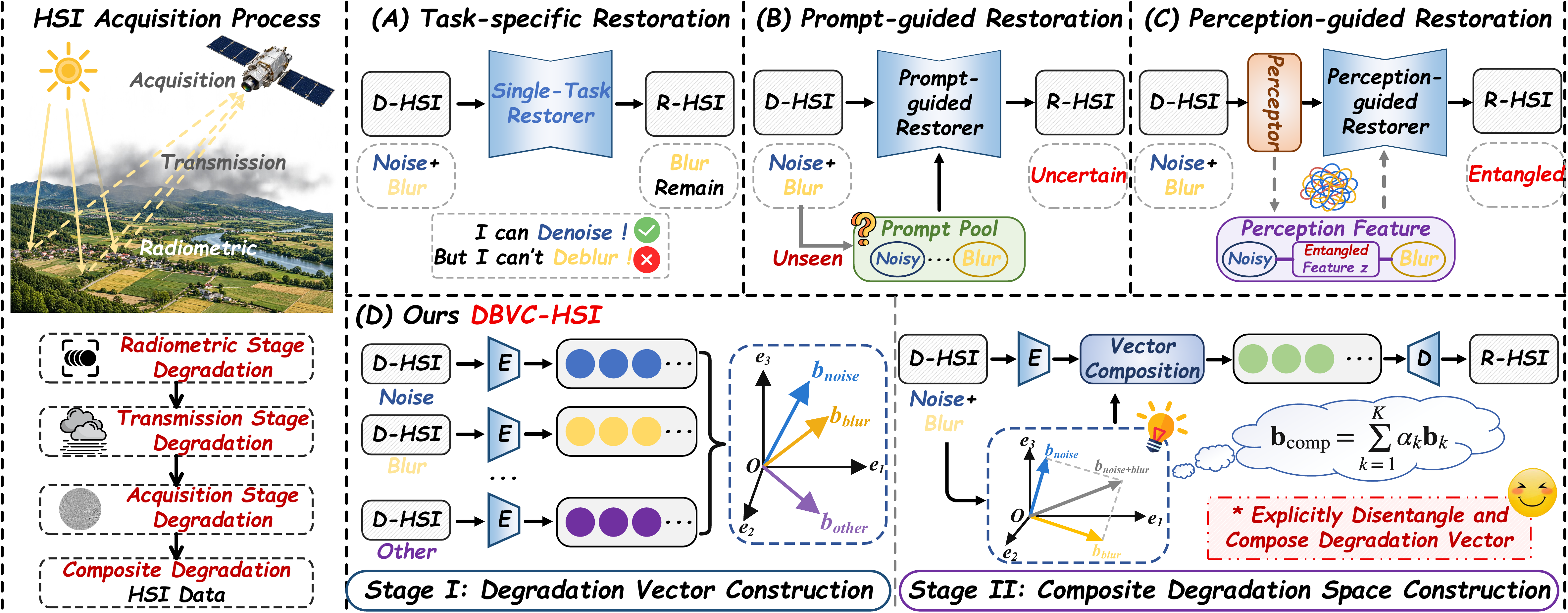}
\captionsetup{hypcap=false,aboveskip=2pt}
\captionof{figure}{Illustration of HSI acquisition degradations and restoration paradigms.}
\label{fig1}
\end{strip}

\blfootnote{$^*$Corresponding author: Jiayu Wang.}
\begin{abstract}
Hyperspectral image (HSI) restoration aims to recover high-quality HSIs from degraded observations. In practice, various factors during image acquisition often introduce multiple degradations into the same image. However, methods designed for individual degradation types struggle to handle such composite degradations. To address this, recent studies have explored unified restoration models that handle diverse degradations within a single framework. Nevertheless, these methods still rely on implicit perception of composite degradations, leaving individual degradation factors entangled and difficult to compose explicitly. This limits their ability to characterize complex degradation combinations and generalize to unseen ones.
To address these limitations, we propose DBVC-HSI, a two-stage unified HSI restoration framework that explicitly separates and composes degradation representations. In Stage I, we construct a basis of degradation vectors from singly degraded HSIs, with each vector capturing the characteristic effects of a distinct degradation type. In Stage II, we build a composite degradation space spanned by these basis vectors and represent the degradation in each input as a weighted combination of the vectors. This formulation provides a structured representation of how different degradations coexist in an HSI and enables a single restoration model to adapt its correction to the specific mixture present in each input. Experimental results show that DBVC-HSI achieves state-of-the-art performance. And, experiments on real-world HSIs further demonstrate its ability to generalize to practical imaging conditions. Our code and checkpoints will be made publicly available.
\end{abstract}
\section{Introduction}
\label{sec:intro}
Hyperspectral images (HSIs) capture spatial structures and detailed spectral information across numerous contiguous bands, enabling fine-grained characterization of material properties and supporting applications such as material identification, land-cover classification, and environmental monitoring~\cite{bioucas2013hyperspectral,rasti2022restoration}. However, sensor noise, optical blur, and atmospheric disturbances during acquisition often compromise spatial details and spectral information, reducing the reliability of subsequent analysis. HSI restoration therefore aims to recover high-quality images from degraded observations, providing reliable data for downstream applications~\cite{zhang2024hsidenoisingreview,wang2018lrtv,wu2026rdltf}.

To address these issues, researchers have developed specialized methods for individual restoration tasks, such as denoising, dehazing, and super-resolution~\cite{wei2021qrnn3d,li2023sst,jiang2020sspsr,tang2024t2hydhz,chen2022nafnet,zamir2022restormer,zhang2021realhsi}. However, real-world HSIs often suffer from multiple degradations simultaneously, making methods designed for individual degradations insufficient for composite restoration. Recent studies have therefore explored unified restoration models that use prompts or degradation-aware information to handle diverse degradations within a single network~\cite{li2022airnet,potlapalli2023promptir,conde2024instructir,wu2025mphsir,wang2026damp,cheng2026prompthsi,pang2024hirdiff}. Despite this progress, these methods primarily characterize composite degradations as a whole, without explicitly distinguishing individual degradation factors and their compositional relationships. On the one hand, the effects of different degradations overlap within a shared representation, making their individual characteristics difficult to distinguish. On the other hand, the absence of an explicit composition mechanism hinders the flexible reuse of learned knowledge of individual degradations for new composition. This limits their ability to represent complex degradation composition and generalize to unseen ones.

Motivated by these observations, we propose DBVC-HSI, a two-stage unified HSI restoration framework that explicitly separates and composes degradation representations. Our core insight stems from a simple yet compelling idea: if each degradation type is represented as a vector, composite degradations can be adaptively characterized by composing these vectors according to vector composition rules. This perspective transforms composite degradation modeling into learning input-dependent composition of reusable degradation vectors, providing an explicit and flexible representation to guide restoration.

In Stage I, we construct a basis of degradation vectors from singly degraded HSIs, with each vector capturing the characteristic effects of a distinct degradation type. Learning these vectors from individual degradations provides separately characterized components for subsequent composition. In Stage II, we build a composite degradation space spanned by these basis vectors and represent the degradation in each input as their weighted combination. Input-dependent weights adapt the composition to the observed degradation mixture, and the resulting representation guides a single restoration model. Together, the two stages establish an explicit composition mechanism that reuses individual degradation representations to characterize diverse composite degradations. Extensive experiments demonstrate that DBVC-HSI achieves state-of-the-art restoration performance, while evaluations on real-world HSIs further validate its applicability to practical imaging conditions.

Our main contributions are summarized as follows:

\begin{itemize}

\item We propose DBVC-HSI, a two-stage unified HSI restoration framework that explicitly separates and composes degradation representations, enabling the reuse of individual degradation knowledge for composite restoration.
\item We construct degradation-specific basis vectors and formulate composite degradation representations as their input-adaptive weighted composition. This establishes an explicit compositional structure for modeling diverse degradation mixtures and guiding restoration.
\item Extensive experiments demonstrate that DBVC-HSI achieves state-of-the-art restoration performance, while evaluations on real-world HSIs further validate its effectiveness under practical imaging conditions.

\end{itemize}

\section{Related Work}
\subsection{Task-Specific Hyperspectral Image Restoration}

Task-specific hyperspectral image restoration methods exploit spatial--spectral characteristics to recover images under particular degradation settings~\cite{bioucas2013hyperspectral,rasti2022restoration,zhang2024hsidenoisingreview,aburaed2023review}. This strategy enables restoration models to incorporate priors and architectures tailored to the target task~\cite{wang2018lrtv,chang2020wlrtr,liu2022mglrta,sarkar2021superpatch,fan2017lrtr}. Several representative methods follow this paradigm. For instance, NGMeet combines global spectral low-rank modeling with non-local spatial similarity for denoising~\cite{he2022ngmeet}; QRNN3D integrates three-dimensional convolutions with quasi-recurrent pooling to capture local spatial--spectral structures and global spectral dependencies~\cite{wei2021qrnn3d}; HSDT combines spatial--spectral separable convolutions with guided spectral attention to improve noise removal~\cite{lai2023hsdt}. Beyond denoising, SSPSR employs shared group convolutions and progressive upsampling for hyperspectral super-resolution~\cite{jiang2020sspsr,mei2017fcnn,akhtar2015bayes,zhang2023essaformer,wu2023hsrdiff}. Tang et al. reformulate hyperspectral dehazing as a spectral super-resolution problem and introduce a spatial--spectral transformer for reconstruction~\cite{tang2024t2hydhz}.

However, task-specific modeling does not inherently account for the coexistence of different degradation processes. Although a denoising model may accommodate multiple noise distributions, this capability does not directly extend to combinations involving blur or missing observations. Such composite degradations require restoration to adapt to the constituent factors and their joint effects~\cite{pang2024hirdiff,zeng2024diffunmix,li2025lrspnpdip,li2026deeprep,wu2026rdltf}. Our work therefore explores a unified framework that reuses representations learned from individual degradations to characterize their combinations, rather than developing a separate restoration model for each degradation setting.

\begin{figure*}[t]
    \centering
    \includegraphics[width=\textwidth]{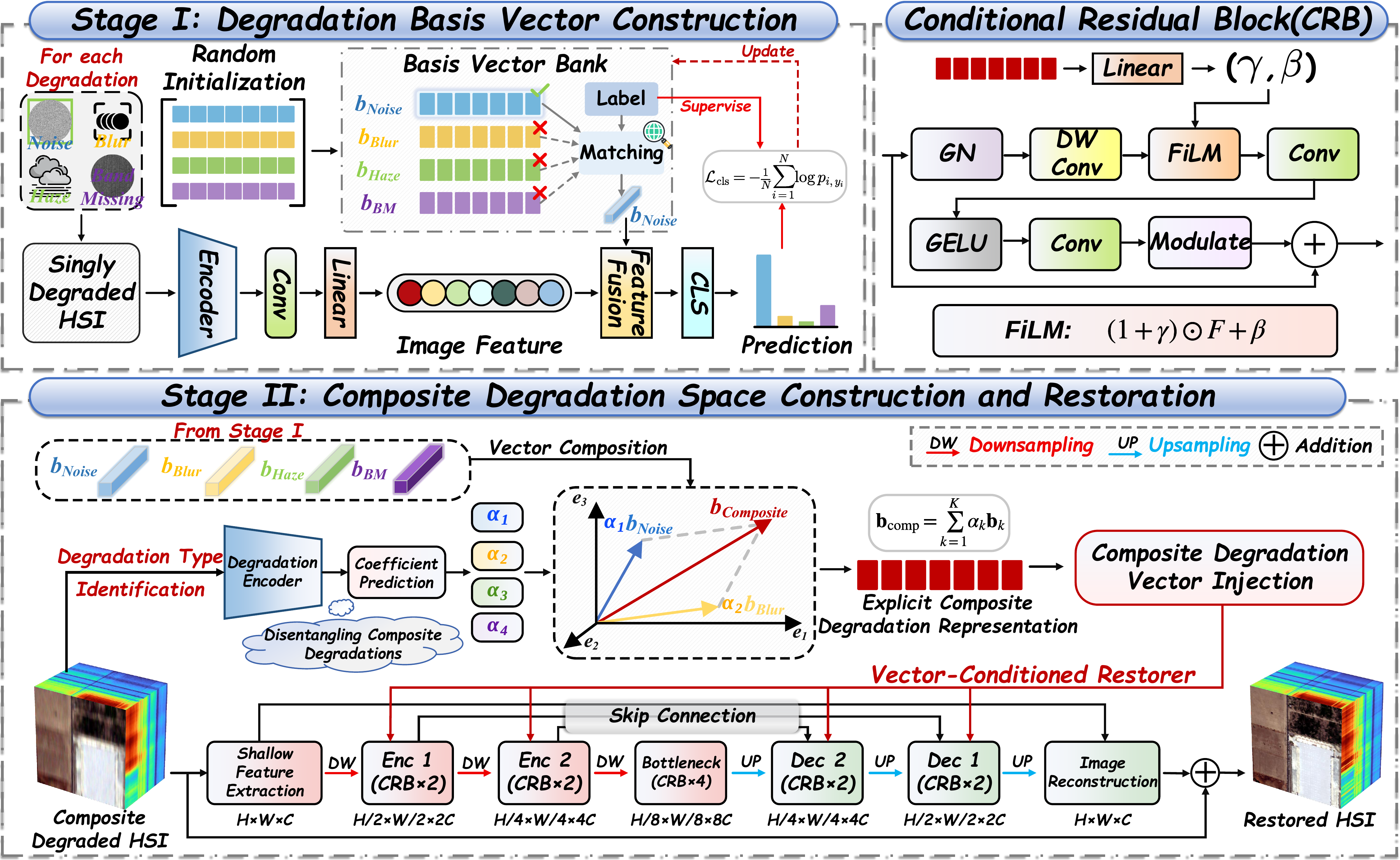}
    \caption{Overview of DBVC-HSI. Stage I learns category-associated degradation basis vectors from singly degraded hyperspectral images. Stage II predicts input-dependent coefficients to compose the learned vectors into a composite degradation representation, which conditions a multiscale restorer.}
    \label{fig:workflow}
\end{figure*}

\subsection{Unified Hyperspectral Image Restoration}

Unified hyperspectral image restoration aims to handle diverse degradation types within a single model~\cite{li2022airnet,potlapalli2023promptir,conde2024instructir}. Existing methods introduce degradation-dependent guidance to adapt feature extraction and reconstruction to different inputs. For instance, PromptHSI combines vision--language prompts with frequency-aware feature modulation to address composite degradations~\cite{cheng2026prompthsi,radford2021clip}. MP-HSIR integrates spectral, textual, and visual prompts, using spectral priors to support spectral reconstruction and text--visual information to guide restoration~\cite{wu2025mphsir}. Furthermore, recent research has explored interpretable degradation characterization. DAMP derives spatial--spectral metrics from degraded observations and uses them as prompts to route adaptive experts, enabling restoration without supplied degradation labels~\cite{wang2026damp}.

Although these methods improve degradation adaptability, characterizing composite degradations remains challenging because different factors can obscure one another. For example, blur suppresses high-frequency details, while noise introduces high-frequency fluctuations, making their effects difficult to distinguish. Thus, prompts or perceptual metrics effective for individual degradations may provide less reliable guidance under composite degradations.

To address this issue, we separate degradation feature learning and composition into two stages. We first learn degradation-specific vectors from singly degraded HSIs, then construct a composite degradation space where input-adaptive weights combine these basis vectors. This enables the reuse of individual degradation knowledge across different combinations and provides structured guidance for unified restoration.

\section{Method}
\label{sec:method}

\subsection{Overview}
\label{sec:overview}

Composite degradations obscure the characteristics of their individual
components, making it difficult to obtain reliable restoration guidance
directly from a degraded observation. Our key idea is to first associate
individual degradation types with learnable vectors and then reuse these
vectors to represent different degradation mixtures. As illustrated in
Fig.~\ref{fig:workflow}, DBVC-HSI implements this idea through two stages:
degradation basis vector construction and composite degradation space
construction with vector-conditioned restoration.

Let $\mathbf{Y}\in\mathbb{R}^{H\times W\times C}$ denote a degraded
hyperspectral image and $\mathbf{X}$ its clean counterpart, where $C$
is the number of spectral bands. Given a basis bank $\mathbf{B}$ and
input-dependent coefficients $\boldsymbol{\alpha}_{\theta}(\mathbf{Y})$,
restoration is formulated as
\begin{equation}
    \widehat{\mathbf{X}}
    =\mathbf{Y}+\mathcal{R}_{\phi}
    \bigl(\mathbf{Y};\mathbf{B}\boldsymbol{\alpha}_{\theta}(\mathbf{Y})\bigr),
    \label{eq:overall_restoration}
\end{equation}
where $\mathcal{R}_{\phi}$ predicts a residual correction.
Stage I establishes the category associations of $\mathbf{B}$ using
singly degraded images. Stage II learns to compose these vectors
according to each observation and translates the resulting representation
into feature modulation throughout $\mathcal{R}_{\phi}$.
The composition operates in a learned representation space; it does not
assume that physical degradation processes are additive.

\subsection{Stage I: Degradation Basis Vector Construction}
\label{sec:basis_construction}

The first stage constructs reusable components for subsequent composition.
For each degradation category, we introduce an independently initialized learnable vector, forming a category-indexed basis bank. These vectors contain no predefined degradation embeddings or manually encoded degradation priors. During training, the category label is used solely to index the corresponding vector, establishing a category-specific parameter update pathway. Through joint optimization with the image features and classification objective, the initially unstructured vectors progressively develop category-associated representations from singly degraded training samples.

\noindent\textbf{Image feature extraction.}
Given a singly degraded image $\mathbf{Y}_i$ with label
$y_i\in\{1,\ldots,K\}$, an image encoder extracts spatial--spectral
features, which are projected into a compact representation:
\begin{equation}
    \mathbf{f}_i
    =\mathcal{P}_{\mathrm{lin}}
    \left(\operatorname{GAP}
    \left[\mathcal{P}_{\mathrm{conv}}
    \bigl(\mathcal{E}_{\theta}(\mathbf{Y}_i)\bigr)\right]\right).
    \label{eq:stage1_feature}
\end{equation}
Here, $\mathcal{E}_{\theta}$ denotes the encoder,
$\mathcal{P}_{\mathrm{conv}}$ and $\mathcal{P}_{\mathrm{lin}}$ denote
convolutional and linear projections, and GAP denotes global average
pooling. The projection produces a sample-dependent feature for
fusion with a category-associated basis vector.

\noindent\textbf{Category-indexed basis learning.}
We randomly initialize a trainable parameter $\mathbf{q}_k\in\mathbb{R}^{d}$
for each category. Its normalized version forms one column of the bank:
\begin{equation}
    \mathbf{B}
    =\left[
    \frac{\mathbf{q}_1}{\|\mathbf{q}_1\|_2+\epsilon},\ldots,
    \frac{\mathbf{q}_K}{\|\mathbf{q}_K\|_2+\epsilon}
    \right]\in\mathbb{R}^{d\times K},
    \label{eq:basis_bank}
\end{equation}
where $\epsilon$ ensures numerical stability and the $k$-th column
is denoted by $\mathbf{b}_k$. Normalization controls vector magnitude,
allowing subsequent coefficients to determine component activation.
We use the term \emph{basis vectors} to denote these learned components.

The label selects the corresponding bank entry through
\begin{equation}
    \mathbf{b}_{y_i}=\mathbf{B}\mathbf{e}_{y_i},
    \label{eq:basis_selection}
\end{equation}
where $\mathbf{e}_{y_i}\in\{0,1\}^{K}$ is the one-hot encoding of
$y_i$. The one-hot label is used to index the corresponding learnable vector from the basis bank. This operation establishes a predefined category-to-parameter assignment without introducing any manually specified degradation representation. The selected vector is subsequently fused with the sample-dependent image feature to facilitate category-associated representation learning.
The selected vector is fused with the image feature:
\begin{equation}
    \mathbf{h}_i=\mathcal{F}_{\psi}
    \bigl(\mathbf{f}_i,\mathbf{b}_{y_i}\bigr).
    \label{eq:stage1_fusion}
\end{equation}
Here, $\mathcal{F}_{\psi}$ denotes the feature-fusion module.
A classification head maps the fused feature to category logits:
\begin{equation}
    \boldsymbol{\ell}_i
    =\mathbf{W}_{\mathrm{cls}}\mathbf{h}_i+\mathbf{a}_{\mathrm{cls}}.
    \label{eq:stage1_logits}
\end{equation}
The predicted probability of category $k$ is
\begin{equation}
    \pi_{i,k}
    =\frac{\exp(\ell_{i,k})}
    {\sum_{j=1}^{K}\exp(\ell_{i,j})}.
    \label{eq:stage1_probability}
\end{equation}

\noindent\textbf{Stage I optimization.}
The classification objective is
\begin{equation}
    \mathcal{L}_{\mathrm{I}}
    =\mathcal{L}_{\mathrm{cls}}
    =-\frac{1}{N}\sum_{i=1}^{N}\log\pi_{i,y_i},
    \label{eq:stage1_loss}
\end{equation}
where $N$ is the batch size. The classification loss jointly optimizes the image encoder, feature-fusion module, classification head, and the selected basis vectors. Each training sample updates the basis vector indexed by its degradation category, allowing different categories to develop separate learnable representations. After training, the learned basis bank is transferred to Stage II as a reusable set of category-associated representations. 

\subsection{Stage II: Composite Degradation Space Construction}
\label{sec:composite_space}

Stage II replaces label-indexed selection with input-dependent vector
composition. Multiple bank entries can contribute simultaneously, allowing
the same learned components to be reused across different degradation
mixtures. The resulting representation is optimized jointly with the
restoration network.

\noindent\textbf{Input-dependent coefficient prediction.}
The degradation encoder produces a compact feature
$\mathbf{h}(\mathbf{Y})$ directly from the degraded observation.
Unlike the Stage I fused feature, this feature does not depend on a
label-selected basis vector. A presence head estimates independent
component activations:
\begin{equation}
    \mathbf{p}(\mathbf{Y})
    =\sigma\bigl(\mathbf{W}_{p}\mathbf{h}(\mathbf{Y})+\mathbf{a}_{p}\bigr),
    \label{eq:stage2_presence}
\end{equation}
where $\sigma$ is the element-wise sigmoid function. A second head
predicts continuous activation strengths:
\begin{equation}
    \mathbf{s}(\mathbf{Y})
    =\sigma\bigl(\mathbf{W}_{s}\mathbf{h}(\mathbf{Y})+\mathbf{a}_{s}\bigr).
    \label{eq:stage2_strength}
\end{equation}
The composition coefficients are obtained by
\begin{equation}
    \boldsymbol{\alpha}(\mathbf{Y})
    =\mathbf{p}(\mathbf{Y})\odot\mathbf{s}(\mathbf{Y}),
    \label{eq:stage2_coefficients}
\end{equation}
where $\odot$ denotes element-wise multiplication.
Independent activations allow several components to be active at once.
The coefficients are not normalized to sum to one, so their values are
not constrained to compete as mutually exclusive class probabilities.
The strength head predicts representation gates rather than calibrated
measurements of physical degradation severity.

\noindent\textbf{Explicit vector composition.}
The composite degradation representation is constructed as
\begin{equation}
    \mathbf{b}_{\mathrm{comp}}(\mathbf{Y})
    =\sum_{k=1}^{K}\alpha_k(\mathbf{Y})\mathbf{b}_k.
    \label{eq:composite_vector}
\end{equation}
As illustrated by the vector-space diagram in
Fig.~\ref{fig:workflow}, each coefficient adjusts the contribution of
one learned direction, and their vector sum represents the input's
estimated degradation mixture. 
The same bank can therefore represent different combinations without
assigning a separate vector to every combination.

\subsection{Vector-Conditioned Restoration}
\label{sec:vector_restoration}

The composite vector guides a multiscale encoder--decoder through
conditional residual blocks (CRBs)~\cite{perez2018film}. Instead of using the vector only at
the network input, we inject it into feature processing at multiple
resolutions, allowing different blocks to respond to the same degradation
mixture through their own modulation parameters.

\noindent\textbf{Multiscale feature encoding.}
A shallow projection first maps the observation to a feature space:
\begin{equation}
    \mathbf{F}_0=\mathcal{P}_{\mathrm{in}}(\mathbf{Y})
    \in\mathbb{R}^{H\times W\times c},
    \label{eq:shallow_features}
\end{equation}
where $c$ is the base feature width. Following the architecture in Fig.~\ref{fig:workflow},
two encoder stages progressively reduce spatial resolution:
\begin{equation}
    \mathbf{F}_{l}
    =\mathcal{S}_{l}^{\mathrm{enc}}
    \bigl(\mathcal{D}_{l}(\mathbf{F}_{l-1});
    \mathbf{b}_{\mathrm{comp}}\bigr),\qquad l=1,2.
    \label{eq:encoder_stages}
\end{equation}
Each $\mathcal{D}_{l}$ performs stride-two downsampling and channel
expansion, and each $\mathcal{S}_{l}^{\mathrm{enc}}$ contains two CRBs.
The feature dimensions are $H/2\times W/2\times2c$ and
$H/4\times W/4\times4c$, respectively.
A further downsampling operation feeds a four-block bottleneck:
\begin{equation}
    \mathbf{F}_{3}
    =\mathcal{S}_{\mathrm{b}}
    \bigl(\mathcal{D}_{3}(\mathbf{F}_{2});
    \mathbf{b}_{\mathrm{comp}}\bigr),
    \label{eq:bottleneck}
\end{equation}
whose feature size is $H/8\times W/8\times8c$.

\noindent\textbf{Composite-vector-conditioned residual blocks.}
For a CRB indexed by $r$ with $c_r$ channels, a block-specific linear
projection generates channel-wise modulation parameters:
\begin{equation}
    \begin{bmatrix}\boldsymbol{\gamma}_r\\\boldsymbol{\beta}_r\end{bmatrix}
    =\mathbf{A}_r\mathbf{b}_{\mathrm{comp}}+\mathbf{a}_r
    \in\mathbb{R}^{2c_r}.
    \label{eq:modulation_parameters}
\end{equation}
Given its input feature $\mathbf{F}$, the block first computes local
spatial responses after group normalization:
\begin{equation}
    \mathbf{U}_r
    =\operatorname{DWConv}_{3\times3,r}
    \bigl(\operatorname{GN}_{r}(\mathbf{F})\bigr).
    \label{eq:local_responses}
\end{equation}
Feature-wise linear modulation then injects the composite representation:
\begin{equation}
    \widetilde{\mathbf{U}}_r
    =(1+\boldsymbol{\gamma}_r)\odot\mathbf{U}_r
    +\boldsymbol{\beta}_r.
    \label{eq:film_modulation}
\end{equation}
The scale and bias are broadcast across spatial positions.
Channel expansion, nonlinear transformation, and projection produce the
residual update:
\begin{equation}
    \mathcal{C}_r(\mathbf{F};\mathbf{b}_{\mathrm{comp}})
    =\mathbf{F}+\rho\,
    \mathcal{P}_{r}^{\mathrm{out}}
    \left(\operatorname{GELU}
    \left[\mathcal{P}_{r}^{\mathrm{exp}}
    (\widetilde{\mathbf{U}}_r)\right]\right).
    \label{eq:conditional_block}
\end{equation}
Both projections are $1\times1$ convolutions: the first expands the
channel width from $c_r$ to $2c_r$, and the second restores $c_r$.
We use $\rho=0.2$ to scale the residual branch. Thus, the vector controls
the feature response through channel-wise affine modulation, while the
identity connection preserves an unmodified feature path.

\noindent\textbf{Progressive reconstruction.}
Starting from $\mathbf{G}_3=\mathbf{F}_3$, the decoder reconstructs
features with corresponding encoder skip connections:
\begin{equation}
    \mathbf{G}_{l}
    =\mathcal{S}_{l}^{\mathrm{dec}}
    \left(\mathcal{M}_{l}
    \left[\operatorname{Cat}
    \bigl(\operatorname{Up}_{l}(\mathbf{G}_{l+1}),\mathbf{F}_{l}\bigr)
    \right];\mathbf{b}_{\mathrm{comp}}\right),
    \quad l=2,1.
    \label{eq:decoder_stages}
\end{equation}
Here, $\operatorname{Up}_{l}$ upsamples to the resolution of
$\mathbf{F}_{l}$, $\mathcal{M}_{l}$ projects the concatenated features
to $2^l c$ channels, and each decoder stage contains two CRBs.
A final upsampling and reconstruction module combines the decoded
feature with the shallow feature $\mathbf{F}_0$ and projects it to
$C$ bands. Its output is the residual correction in
Eq.~\eqref{eq:overall_restoration}.
The same $\mathbf{b}_{\mathrm{comp}}$ conditions all CRBs through
separate projections, so its influence can differ across network depths.

\begin{figure*}[t]
    \centering
    \includegraphics[width=\textwidth]{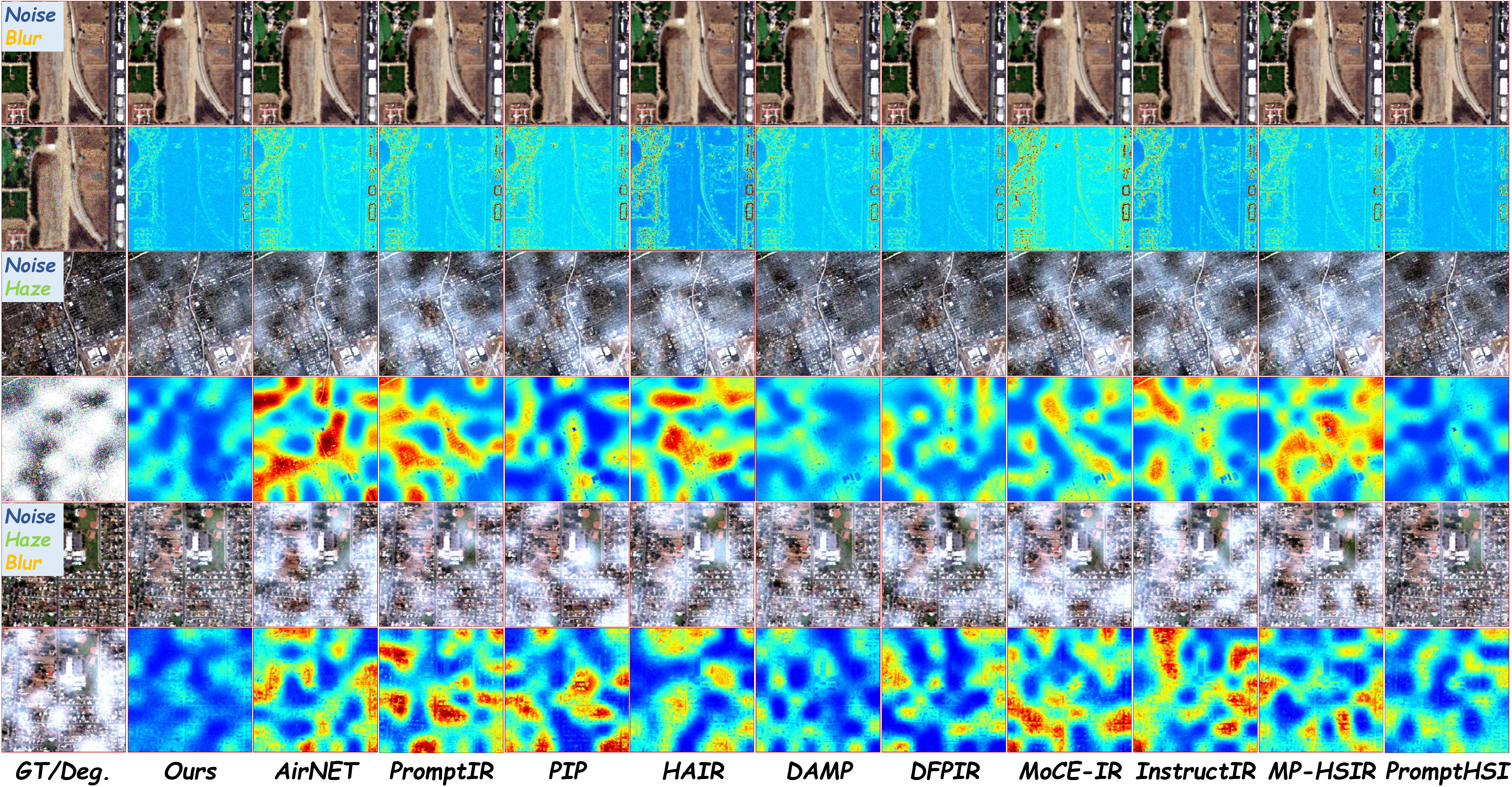}
    \caption{
        Visual comparison under noise-blur, noise-haze,
        and noise-haze-blur degradations.
        The first column shows GT and degraded
        observations, the remaining columns present
        DBVC-HSI and competing methods.
    }
    \label{fig:qualitative_comparison}
\end{figure*}

\subsection{Training Objectives}
\label{sec:training_inference}

Stage I is optimized using Eq.~\eqref{eq:stage1_loss}.
For Stage II, paired clean and degraded images supervise the restoration
network and the input-dependent composition mechanism jointly.
We combine complementary image reconstruction terms:
\begin{equation}
    \mathcal{L}_{\mathrm{rest}}
    =\mathcal{L}_{1}
    +0.01\mathcal{L}_{\mathrm{MSE}}
    +0.001\mathcal{L}_{\mathrm{SAM}}
    +0.05\mathcal{L}_{\mathrm{grad}}.
    \label{eq:restoration_loss}
\end{equation}
The first two terms are mean absolute and mean squared errors.
The spectral-angle term measures the mean angle between predicted and
reference spectral vectors in degrees. The gradient term averages the
mean absolute errors of horizontal and vertical first-order differences.
Together, these terms constrain radiometric accuracy, spectral shape,
and spatial detail.

For each training sample, the degradation composition is known from the synthesis process. We therefore apply binary cross-entropy to the presence logits and penalize activations corresponding to absent degradation categories. Specifically,
$\mathcal{L}_{\mathrm{label}}$ applies binary cross-entropy to the
presence logits, and $\mathcal{L}_{\mathrm{inactive}}$ averages
$(1-y_{i,k})\alpha_{i,k}$ over annotated samples and categories.
Here, $y_{i,k}$ is the binary presence annotation for category $k$.
These terms are omitted for samples without valid annotations.
To limit drift from the pretrained category associations,
$\mathcal{L}_{\mathrm{anchor}}$ averages
$1-\mathbf{b}_k^{\top}\mathbf{b}_k^{(0)}$ over normalized bank entries.
The Stage II objective is
\begin{equation}
    \mathcal{L}_{\mathrm{II}}
    =\mathcal{L}_{\mathrm{rest}}
    +0.2\mathcal{L}_{\mathrm{label}}
    +0.05\mathcal{L}_{\mathrm{inactive}}
    +0.01\mathcal{L}_{\mathrm{anchor}}.
    \label{eq:stage2_loss}
\end{equation}
Restoration gradients pass through both the conditional blocks and the
vector composition pathway, adapting the coefficients and basis vectors
to image reconstruction.

\begin{table*}[t]
    \centering
    \caption{
        Comparison on single-degradation restoration.
        Red bold and blue underlined values indicate
        the best and second-best distinct values in each
        column, respectively; ties share the same rank.
        ``--'' indicates an unevaluated task.
    }
    \label{tab:single_restoration}
    \setlength{\tabcolsep}{3pt}
    \renewcommand{\arraystretch}{1.12}
    \resizebox{\textwidth}{!}{%
    \begin{tabular}{l*{12}{c}}
        \toprule
        Method
        & \multicolumn{3}{c}{Denoising}
        & \multicolumn{3}{c}{Deblurring}
        & \multicolumn{3}{c}{Dehazing}
        & \multicolumn{3}{c}{Completion} \\
        \cmidrule(lr){2-4}
        \cmidrule(lr){5-7}
        \cmidrule(lr){8-10}
        \cmidrule(lr){11-13}
        & PSNR$\uparrow$ & SSIM$\uparrow$ & SAM$\downarrow$
        & PSNR$\uparrow$ & SSIM$\uparrow$ & SAM$\downarrow$
        & PSNR$\uparrow$ & SSIM$\uparrow$ & SAM$\downarrow$
        & PSNR$\uparrow$ & SSIM$\uparrow$ & SAM$\downarrow$ \\
        \midrule

        \rowcolor{groupbackground}
        \multicolumn{13}{l}{
            \textit{Task-specific restoration}
        } \\

        SERT~\cite{li2023sert}
        & 40.186 & 0.959 & 2.914
        & -- & -- & --
        & -- & -- & --
        & -- & -- & -- \\

        SSUMamba~\cite{fu2024ssumamba}
        & 40.732 & \dbsecond{0.965} & 2.683
        & -- & -- & --
        & -- & -- & --
        & -- & -- & -- \\

        SNLSR~\cite{hu2024snlsr}
        & -- & -- & --
        & 41.286 & 0.973 & 2.317
        & -- & -- & --
        & -- & -- & -- \\

        SRDNet~\cite{liu2024srdnet}
        & -- & -- & --
        & 39.842 & 0.961 & 2.756
        & -- & -- & --
        & -- & -- & -- \\

        AACNet~\cite{xu2023aacnet}
        & -- & -- & --
        & -- & -- & --
        & 32.684 & 0.914 & 4.726
        & -- & -- & -- \\

        PSGNet~\cite{liu2026psgnet}
        & -- & -- & --
        & -- & -- & --
        & 33.517 & 0.929 & 4.083
        & -- & -- & -- \\

        PFGIN~\cite{wu2025pfgin}
        & -- & -- & --
        & -- & -- & --
        & -- & -- & --
        & 32.846 & 0.823 & 4.967 \\

        3DeepRep~\cite{li2026deeprep}
        & -- & -- & --
        & -- & -- & --
        & -- & -- & --
        & 33.572 & 0.849 & 4.538 \\

        \midrule
        \rowcolor{groupbackground}
        \multicolumn{13}{l}{
            \textit{Unified hyperspectral restoration}
        } \\

        MP-HSIR~\cite{wu2025mphsir}
        & 40.918 & 0.963 & 2.781
        & 38.824 & 0.924 & 3.286
        & 36.973 & 0.941 & 3.482
        & 43.284 & 0.941 & 2.692 \\

        DAMP~\cite{wang2026damp}
        & \dbbest{41.386}
        & \dbbest{0.967}
        & \dbbest{2.529}
        & \dbsecond{43.372}
        & \dbbest{0.980}
        & \dbsecond{2.264}
        & \dbsecond{38.286}
        & \dbsecond{0.957}
        & \dbsecond{3.217}
        & \dbbest{45.816}
        & \dbsecond{0.956}
        & \dbsecond{2.326} \\

        PromptHSI~\cite{cheng2026prompthsi}
        & 40.647 & 0.961 & 2.847
        & 35.824 & 0.902 & 3.761
        & 33.428 & 0.931 & 4.156
        & 35.695 & 0.851 & 4.472 \\

        \midrule
        \rowcolor{oursbackground}
        \textbf{DBVC-HSI (Ours)}
        & \dbsecond{41.257}
        & \dbbest{0.967}
        & \dbsecond{2.601}
        & \dbbest{43.418}
        & \dbsecond{0.979}
        & \dbbest{2.037}
        & \dbbest{40.562}
        & \dbbest{0.960}
        & \dbbest{3.192}
        & \dbsecond{43.924}
        & \dbbest{0.958}
        & \dbbest{2.281} \\

        \bottomrule
    \end{tabular}%
    }
\end{table*}
\begin{table}[t]
    \centering
    \caption{
        Comparison under composite degradations.
        Entries follow PSNR / SSIM / SAM.
        Red bold and blue underlined values indicate
        the best and second-best results.
    }
    \label{tab:composite_restoration}
    \setlength{\tabcolsep}{3pt}
    \renewcommand{\arraystretch}{1.13}
    \resizebox{\columnwidth}{!}{%
    \begin{tabular}{lcc}
        \toprule
        Method
        & Two Degradations
        & Three Degradations \\
        \midrule

        AirNet~\cite{li2022airnet}
        & 25.721 / 0.882 / 6.318
        & 18.833 / 0.819 / 7.649 \\

        MP-HSIR~\cite{wu2025mphsir}
        & 28.416 / 0.901 / 5.472
        & 21.287 / 0.842 / 7.316 \\

        PromptIR~\cite{potlapalli2023promptir}
        & 26.804 / 0.889 / 5.902
        & 19.624 / 0.828 / 7.542 \\

        DAMP~\cite{wang2026damp}
        & \dbsecond{29.083} / \dbbest{0.916} / 5.163
        & \dbsecond{23.134} / \dbsecond{0.861} / 6.854 \\

        PIP~\cite{LI2026114401}
        & 27.536 / 0.895 / 5.621
        & 20.913 / 0.839 / 7.283 \\

        PromptHSI~\cite{cheng2026prompthsi}
        & 28.862 / \dbsecond{0.912} / \dbsecond{5.146}
        & 22.318 / 0.848 / \dbsecond{6.672} \\

        HAIR~\cite{cao2024hair}
        & 27.164 / 0.894 / 5.783
        & 21.542 / 0.846 / 7.124 \\

        InstructIR~\cite{conde2024instructir}
        & 27.802 / 0.898 / 5.660
        & 21.824 / 0.850 / 7.041 \\

        DFPIR~\cite{Tian_2025_CVPR}
        & 28.021 / 0.900 / 5.581
        & 22.071 / 0.853 / 6.963 \\

        MoCE-IR~\cite{Zamfir_2025_CVPR}
        & 28.214 / 0.904 / 5.520
        & 22.491 / 0.855 / 6.910 \\

        \midrule
        \rowcolor{oursbackground}
        \textbf{DBVC-HSI (Ours)}
        & \dbbest{29.254} / \dbbest{0.916} / \dbbest{5.108}
        & \dbbest{24.497} / \dbbest{0.872} / \dbbest{6.581} \\

        \bottomrule
    \end{tabular}%
    }
\end{table}

\section{Experiments}
\label{sec:experiments}

\subsection{Experimental Settings}
\label{sec:experimental_settings}

\noindent\textbf{Dataset and degradation settings.}
We use the AVIRIS hyperspectral data employed in
PromptHSI~\cite{cheng2026prompthsi}, retaining 172 spectral
bands after preprocessing.
We randomly select subsets to construct the training,
validation, and test sets.
The splits are established before patch extraction,
with no source-image overlap across them.
The selected samples and synthesized test observations
are fixed across all compared methods and ablation variants.

Our experiments cover eight degradation types, including
three completion settings, three blurring settings,
noise, and haze.
We evaluate both singly degraded observations and
composite observations containing mixtures of two or
three degradation types. Detailed experimental settings
are provided in the Supplementary Material.

\noindent\textbf{Compared methods.}
We compare DBVC-HSI with eight task-specific methods
and ten unified restoration methods.
The task-specific methods include
SERT~\cite{li2023sert} and
SSUMamba~\cite{fu2024ssumamba} for denoising;
SNLSR~\cite{hu2024snlsr} and
SRDNet~\cite{liu2024srdnet} for deblurring;
AACNet~\cite{xu2023aacnet} and
PSGNet~\cite{liu2026psgnet} for dehazing; and
PFGIN~\cite{wu2025pfgin} and
3DeepRep~\cite{li2026deeprep} for completion.
The unified methods include
AirNet~\cite{li2022airnet},
PromptIR~\cite{potlapalli2023promptir},
PIP~\cite{LI2026114401},
HAIR~\cite{cao2024hair},
InstructIR~\cite{conde2024instructir},
MP-HSIR~\cite{wu2025mphsir},
DAMP~\cite{wang2026damp},
PromptHSI~\cite{cheng2026prompthsi},
DFPIR~\cite{Tian_2025_CVPR}, and
MoCE-IR~\cite{Zamfir_2025_CVPR}.
These methods cover both HSI-oriented restoration
and general-purpose all-in-one restoration,
providing a broad comparison.

\noindent\textbf{Evaluation metrics.}
We report peak signal-to-noise ratio (PSNR)~\cite{huynh2008psnr},
structural similarity (SSIM)~\cite{wang2004ssim}, and spectral angle mapper
(SAM)~\cite{kruse1993sips} to assess reconstruction accuracy, structural
preservation, and spectral fidelity, respectively.

\noindent\textbf{Implementation details.}
DBVC-HSI is implemented in PyTorch and trained on an
NVIDIA GeForce RTX 5070 GPU.
Stage~I learns degradation-specific basis vectors from
singly degraded observations for 60 epochs.
Stage~II trains the composition and restoration modules
for 100 epochs.
For both stages, the initial learning rate is set to
$2\times10^{-4}$ and gradually reduced to $1\times10^{-6}$
using cosine annealing. For general-purpose image restoration methods,
their input and output layers are adapted to accommodate
the 172-band hyperspectral inputs while retaining
their original restoration architectures.

\subsection{Comparison with State-of-the-Art Methods}
\label{sec:sota_comparison}

Our evaluation covers both individual degradations and composite degradations of increasing complexity. Comprehensive experimental results are provided in the Supplementary Material.
\subsubsection{Quantitative Analysis}
\label{sec:quantitative_analysis}

\noindent\textbf{Single-degradation restoration.}
Table~\ref{tab:single_restoration} summarizes the comparison
on denoising, deblurring, dehazing, and completion.
DBVC-HSI ranks first
on most task-metric pairs, including ties, while remaining
competitive on the other metrics.
It achieves the highest PSNR and lowest SAM for
deblurring, leads all three metrics for dehazing,
and obtains the highest SSIM and lowest SAM for completion.
Its denoising performance is also competitive with the
strongest unified baseline.

\noindent\textbf{Composite-degradation restoration.}
Table~\ref{tab:composite_restoration} compares DBVC-HSI
with ten unified restoration methods under two- and
three-degradation settings.
The comparison includes both HSI-oriented methods
and general-purpose all-in-one restoration approaches.
DBVC-HSI achieves the highest PSNR under two degradations
and consistently outperforms all compared methods across
the three metrics under three degradations.
These results demonstrate the effectiveness of
degradation basis vector composition in representing
coexisting degradation factors and handling increasingly
complex degradation scenarios.

\begin{table*}[t]
    \centering
    \caption{
        Ablation results for basis construction, vector composition,
        and conditional modulation.
        Red bold and blue underlined values indicate the best
        and second-best results.
    }
    \label{tab:ablation}
    \setlength{\tabcolsep}{2pt}
    \renewcommand{\arraystretch}{1.08}

    \begin{minipage}[t]{0.32\textwidth}
        \centering
        \footnotesize
        \makebox[\linewidth][c]{\textit{(a) Basis construction}}\\[2pt]
        \begin{tabular*}{\linewidth}{@{\extracolsep{\fill}}lccc}
            \toprule
            Setting & PSNR$\uparrow$ & SSIM$\uparrow$ & SAM$\downarrow$ \\
            \midrule
            Fixed random & 26.914 & 0.873 & 6.427 \\
            Joint learning
            & \dbsecond{27.526}
            & \dbsecond{0.886}
            & \dbsecond{6.102} \\
            Shared vector & 27.183 & 0.879 & 6.286 \\
            \rowcolor{oursbackground}
            \textbf{Default}
            & \dbbest{27.739}
            & \dbbest{0.890}
            & \dbbest{5.955} \\
            \bottomrule
        \end{tabular*}
    \end{minipage}
    \hfill
    \begin{minipage}[t]{0.32\textwidth}
        \centering
        \footnotesize
        \makebox[\linewidth][c]{\textit{(b) Vector composition}}\\[2pt]
        \begin{tabular*}{\linewidth}{@{\extracolsep{\fill}}lccc}
            \toprule
            Setting & PSNR$\uparrow$ & SSIM$\uparrow$ & SAM$\downarrow$ \\
            \midrule
            Uniform & 27.082 & 0.877 & 6.354 \\
            Static learned
            & \dbsecond{27.364}
            & \dbsecond{0.884}
            & \dbsecond{6.173} \\
            Top-1 & 26.851 & 0.869 & 6.518 \\
            \rowcolor{oursbackground}
            \textbf{Default}
            & \dbbest{27.739}
            & \dbbest{0.890}
            & \dbbest{5.955} \\
            \bottomrule
        \end{tabular*}
    \end{minipage}
    \hfill
    \begin{minipage}[t]{0.32\textwidth}
        \centering
        \footnotesize
        \makebox[\linewidth][c]{\textit{(c) Conditional modulation}}\\[2pt]
        \begin{tabular*}{\linewidth}{@{\extracolsep{\fill}}lccc}
            \toprule
            Setting & PSNR$\uparrow$ & SSIM$\uparrow$ & SAM$\downarrow$ \\
            \midrule
            None & 26.627 & 0.861 & 6.743 \\
            Scale only
            & \dbsecond{27.481}
            & \dbsecond{0.886}
            & \dbsecond{6.124} \\
            Bias only & 27.316 & 0.882 & 6.208 \\
            \rowcolor{oursbackground}
            \textbf{Default}
            & \dbbest{27.739}
            & \dbbest{0.890}
            & \dbbest{5.955} \\
            \bottomrule
        \end{tabular*}
    \end{minipage}
\end{table*}

\subsubsection{Qualitative Analysis}
\label{sec:qualitative_analysis}

Figure~\ref{fig:qualitative_comparison} compares restoration
results under noise-blur, noise-haze, and
noise-haze-blur degradations.
The examples contain roads, buildings, and vegetation,
allowing inspection of object boundaries, local textures,
and the visibility of structures affected by degradation.

In the displayed haze-containing examples, several
competing results retain visible haze or lose local
contrast, whereas the DBVC-HSI outputs show clearer
spatial structures.
The noise-blur example additionally highlights the
balance between suppressing corruption and retaining
fine details.
These visual comparisons provide a complementary view
of spatial restoration, while spectral preservation
is examined separately through spectral profiles.

\subsection{Spectral Error Comparison}
\label{sec:spectral_comparison}

We compare spectral reconstruction errors against the
ground truth at identical spatial locations, using the
same intensity scale across methods.
As shown in the Supplementary Material, DBVC-HSI achieves
the lowest spectral errors among the compared methods
at the evaluated locations.
These results demonstrate its ability to preserve spectral
information under degradation, complementing the
image-level SAM evaluation.

\subsection{Restoration under Real-World Degradations}
\label{sec:real_world}

We evaluate DBVC-HSI on real-world HSI observations with
unknown degradations. Since clean GT is unavailable,
quantitative metrics cannot be computed, and visual
comparisons are provided in the Supplementary Material.
DBVC-HSI better preserves fine structures while suppressing
residual degradations, demonstrating its adaptability to
unknown degradation mixtures.

\subsection{Ablation Studies}
\label{sec:ablation}

We conduct ablation studies on three key designs: basis-vector
construction, vector composition, and conditional modulation.
The results are summarized in the three panels of
Table~\ref{tab:ablation}: (a) basis-vector construction,
(b) vector composition, and (c) conditional modulation.
For each design, we vary its configuration while keeping
the remaining components unchanged.

\noindent\textbf{(a) Basis-vector construction.}
To investigate the effectiveness of the proposed two-stage
basis-vector construction, we compare four configurations:
(i) \textit{Fixed random}, which uses randomly initialized
basis vectors without updating them;
(ii) \textit{Joint learning}, which learns the category-associated
basis vectors directly during Stage II without Stage I pretraining;
(iii) \textit{Shared vector}, which uses a single learnable vector
shared across degradation categories and scales it using the sum
of the predicted coefficients; and
(iv) \textit{Default}. As shown in panel (a) of Table~\ref{tab:ablation},
the default configuration achieves the best performance across
all metrics, followed by joint learning. This supports constructing
category-associated representations before composite-degradation
restoration.

\noindent\textbf{(b) Vector composition.}
To evaluate input-adaptive vector composition, we compare:
(i) \textit{Uniform}, which assigns an equal coefficient of $1/K$
to each basis vector;
(ii) \textit{Static learned}, which learns coefficients shared
across all input samples;
(iii) \textit{Top-1}, which retains only the basis vector with
the highest predicted coefficient while preserving its magnitude; and
(iv) \textit{Default}.
Panel (b) of Table~\ref{tab:ablation} shows that the default
configuration achieves the best performance, while static learned
composition is the strongest alternative. These results support
adapting the composition coefficients to each degradation observation
to represent multiple coexisting degradation components.

\noindent\textbf{(c) Conditional modulation.}
To investigate the contribution of the two affine modulation terms
in the conditional residual blocks, we compare:
(i) \textit{None}, which removes both scale and bias modulation;
(ii) \textit{Scale only}, which retains multiplicative modulation
while removing the additive term;
(iii) \textit{Bias only}, which retains additive modulation while
removing the multiplicative term; and
(iv) \textit{Default}.
As shown in panel (c) of Table~\ref{tab:ablation}, the default
configuration achieves the best performance, followed by scale-only
modulation. This indicates that the multiplicative and additive
terms provide complementary conditioning capabilities.

\section{Conclusion}
\label{sec:conclusion}

We presented DBVC-HSI, a two-stage framework for unified
hyperspectral image restoration through explicit degradation
basis-vector composition.
Stage~I learns degradation-specific basis vectors from
singly degraded observations.
Stage~II adaptively composes these vectors to represent
coexisting degradations and conditions a shared restoration
network on the resulting representation.
This formulation enables the reuse of individual degradation
representations across different compositions, providing
structured guidance for composite restoration.
Future work will investigate spatially varying compositions
and degradation types beyond the learned basis bank.
{
    \small
    \bibliographystyle{ieeenat_fullname}
    \bibliography{main}
}

\end{document}